%% file: main.tex
\documentclass[10pt,twocolumn,letterpaper]{article}

\usepackage[pagenumbers]{cvpr} 

\input{preamble}

\usepackage[table]{xcolor}
\definecolor{cvprblue}{rgb}{0.21,0.49,0.74}
\usepackage[pagebackref,breaklinks,colorlinks,allcolors=cvprblue]{hyperref}

\def\confName{CVPR}
\def\confYear{2027}

\title{ EdiTok: Learning to Edit 3D Scenes in Token Space}

\author{
Maria Parelli$^{1,3}$ \qquad
Mohammad Asim$^{3}$ \qquad
Michael Niemeyer$^{2}$ \qquad
Michael Oechsle$^{2}$
\vspace{4px}
\\
Federico Tombari$^{2}$ \qquad
Andreas Geiger$^{1}$ \qquad
Jan Eric Lenssen$^{3}$
\vspace{4px}
\\
\vspace{5px}\\
{\small
$^{1}$University of Tübingen, Tübingen AI Center \quad
$^{2}$Google Zurich \quad
$^{3}$Max Planck Institute for Informatics, Saarland Informatics Campus
}
}

\begin{document}
\twocolumn[{%
\renewcommand\twocolumn[1][]{#1}%
\maketitle
\begin{center}
    \captionsetup{type=figure}
    \includegraphics[width=\textwidth]{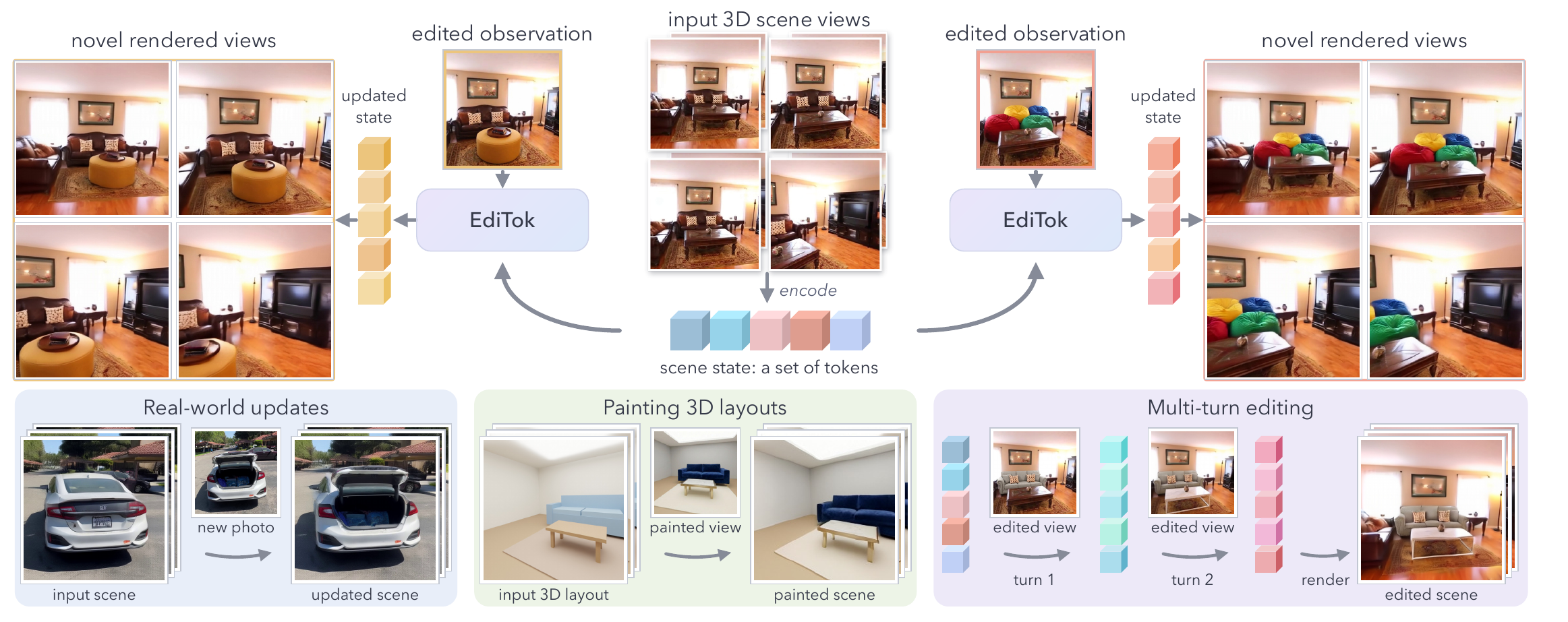}
    \captionof{figure}{\textbf{3D scene editing through latent token updates.} EdiTok represents a 3D scene as a compact latent state,
encoded from posed views. Given a single edited view of the scene, it updates this state directly in token space.
By decoupling state evolution from rendering, our method achieves flexible, efficient and consistent user-guided 3D edits and extends naturally to a range of applications, such as scene state updating based on new real-world evidence, painting synthetic 3D layouts and multi-turn editing.
    }
    \label{fig:teaser}
\end{center}
}]

\input{sec/0_abstract}    
\input{sec/1_intro}
\input{sec/2_relwork}

\input{sec/3_method}
\input{sec/4_experiments}

\input{sec/5_conclusion}


{
    \small
    \bibliographystyle{ieeenat_fullname}
    \bibliography{main}
}


\end{document}

%% file: preamble.tex
\usepackage{xspace}

\definecolor{rowhighlight}{gray}{0.9}

\newcommand{\myparagraph}[1]{\vspace{0.34em}\noindent\textbf{#1.}\;}
\usepackage{booktabs,xcolor,listings,graphicx}
\usepackage[most]{tcolorbox}
\newtcblisting{promptbox}[1]{%
  breakable, enhanced, listing only,
  colback=black!2, colframe=black!55, colbacktitle=black!55, coltitle=white,
  fonttitle=\bfseries\footnotesize, title={#1},
  boxrule=0.4pt, arc=1.5pt, left=3pt, right=3pt, top=2pt, bottom=2pt, toptitle=1pt, bottomtitle=1pt,
  listing options={basicstyle=\ttfamily\fontsize{5.6}{6.6}\selectfont, columns=fullflexible,
                   keepspaces=true, breaklines=true, breakindent=0pt}}
\newlength{\exw}


%% file: sec/0_abstract.tex
\begin{abstract}
Despite significant progress in 3D scene synthesis, flexibly updating 3D representations from new or edited observations remains an open challenge. We introduce EdiTok: a novel approach that moves beyond per-instance optimization or 2D frame-level editing by learning to update a compact, token-based scene representation. We train a Diffusion Transformer to learn a generative transformation of the source scene tokens conditioned on a single edited view. We achieve this through a scalable pipeline for constructing 3D source-edit scene pairs from real-world panoramas, resulting in a dataset with 10K paired editing samples. We show that this enables our model to learn diverse scene updates and generalize beyond edit types seen in training. Our method outperforms previous 3D editing approaches in edit fidelity and consistency, while its compact formulation naturally enables efficient updates across many applications, including multi-turn editing, modeling evolving real-world environments, and turning 3D layouts into realistic scenes. Our project webpage is: \href{https://mparelli.github.io/editok}{https://mparelli.github.io/editok}.
\end{abstract}

%% file: sec/1_intro.tex
\section{Introduction}
\label{sec:intro}

Recent advances in generative modeling have enabled the reconstruction and synthesis of increasingly realistic, complete 3D scene representations~\cite{cat3d, seva, lyra,gen3r,worldstereo,flashworld,prometheus,hyworld2,worldlabs2026atlas}. Once built, however, these representations are largely fixed: incorporating a change, such as an added or removed object, a different material, or an altered shape, typically requires re-optimizing the representation~\cite{instructnerf2nerf, gaussianeditor_chen, instructgs2gs, dreameditor,gaussctrl,editsplat} or rebuilding it from scratch~\cite{3dego, spinnerf}. Many applications instead need a scene representation that can be \emph{revised}: given a single new or edited observation, the entire 3D scene should be updated consistently. This capability underlies interactive 3D editing, where users specify modifications in a familiar 2D view~\cite{iceg, tinker}. It is equally central to 3D world modeling, where an internal scene state must remain consistent with new changes in the environment~\cite{persistentworld} and be modified in response to interactions~\cite{persist}. Despite progress in 3D generation, flexibly updating complete 3D scenes from observations remains an open challenge.
In this work, we present the first method that can perform general updates and edits on \emph{tokenized scenes} from a single updated view, which opens up a wide range of applications such as user-guided edits of 3D scenes, state updates from real-world observations, or multi-turn edits (c.f. ~\cref{fig:teaser}). 

Early editing methods primarily relied on per-scene optimization~\cite{gaussianeditor_chen,gaussctrl,consistdreamer}, leveraging 2D priors to guide edits of 3D representations, either through iterative dataset updates~\cite{instructnerf2nerf,instructgs2gs} or score distillation~\cite{dreameditor, tipeditor}. 
A key limitation of these approaches is their reliance on 2D priors with limited 3D awareness, which can lead to multi-view inconsistencies~\cite{consistdreamer,vcedit} and difficulties in handling geometric deformations~\cite{instructnerf2nerf}. Recently, feed-forward methods~\cite{tinker,vip3de,omni3dedit, editcast3d} build on multi-view and video priors to propagate edits across viewpoints. While promising, the underlying premise remains view-level edit propagation followed by 3D reconstruction. Without a shared underlying 3D scene representation, potential inconsistencies between edits can affect subsequent reconstruction~\cite{editcast3d}.

 In contrast, our approach shifts 
 toward direct manipulation of a compact latent scene representation. Enabled by recent learned representations that encode 3D scenes as compact sets of latent tokens~\cite{scenetok}, we reformulate 3D editing as a transformation in token space from a single modified view. 
 This compact formulation enables learning from fewer training samples, while updating a shared scene state encourages consistency across all rendered views. The update is performed by a rectified flow Diffusion Transformer~\cite{dit}, which is conditioned on the source scene tokens and a new or edited observation. A decoder can render the modified scene representation from novel viewpoints.

A core obstacle to training 3D editors is the scarcity of large-scale, 3D-consistent scene editing datasets. Existing datasets are largely restricted to either synthetic, procedurally generated environments~\cite{thinkinginboxes, jointedit3d,object3dit, editroom} or per-view 2D edits~\cite{vggtedit}. The former often rely on predefined sets of 3D assets and simpler procedural edits and lack the diversity of real-world elements and scene configurations. The latter often introduce multi-view inconsistencies that hinder substantial geometric and compositional changes. We bridge this gap by introducing a scalable framework to construct 3D editing data from real-world panoramas, resulting in the AlterScenes-10k dataset. A key advantage of our pipeline is its scalability. It is agnostic to edit type and benefits from the capabilities of the underlying 2D editor, allowing us to build data spanning a range of free-form edits, from additions, removals and replacements to compositional instructions, modifying both the shape and texture of multiple elements. Our dataset design enables learning a generalizable mechanism for updating 3D scene states, extending beyond the editing operations seen during training to unseen edit types and real-world scene changes. 
In experiments, we demonstrate that EdiTok significantly outperforms existing scene editing methods in visual fidelity and consistency, across a variety of metrics.

In summary, our main contributions are:
\begin{itemize}
    \item A novel paradigm for 3D scene editing that formulates edits
    as generative updates to a compact, tokenized scene state
    conditioned on a single modified observation.

    \item A scalable pipeline for constructing AlterScenes-10k,
    a novel dataset of source-edit 3D scene pairs
    from real-world panoramas.

    \item A formulation which outperforms editing baselines, while extending naturally to real-world scene evolution, multi-turn editing and painting 3D layouts.
\end{itemize}

%% file: sec/2_relwork.tex
\section{Related Works}
\label{sec:relwork}
EdiTok is a latent 3D editor that repurposes 1D tokenization and single-view generative priors to update scene representations given a single edited view. EdiTok directly updates the latent tokens, providing a promising alternative to existing works on 3D editing.

\myparagraph{3D Scene Generation}
Recent works~\cite{song2025historyguided, cat3d, seva, worldlabs2026atlas,lyra} on scene generation predict unseen views from a single image using video diffusion models. However, view-space representations are inherently redundant, with spatial overlap across neighboring frames resulting in more tokens than required. LVSM~\cite{lvsm} and its variants~\cite{lvsm, rayzer, xfactor} propose fixed-length 1D tokenization, disentangling the representation from the spatial grids and providing a compact set of tokens. Most recently, 3D-RAE~\cite{wei20263dsceneworth1k} proposes a similar representation extracted from pretrained visual encoder features and applies additional geometric supervision. Both use a high-dimensional token space; thus, they are not inherently well-suited for diffusion modeling. 3D-RAE circumvents this via training recipes from RAE~\cite{rae}. SceneTok~\cite{scenetok} proposes a strongly compressed, diffusable token space, alongside a lightweight generative renderer that can account for uncertainty in the representation when rendering from novel trajectories. 
This simplified representation provides a natural basis for our method that edits the shared scene state, allowing the edits to propagate across rendered viewpoints.

\begin{figure*}[ht]
    \centering
    \includegraphics[width=0.97\linewidth]{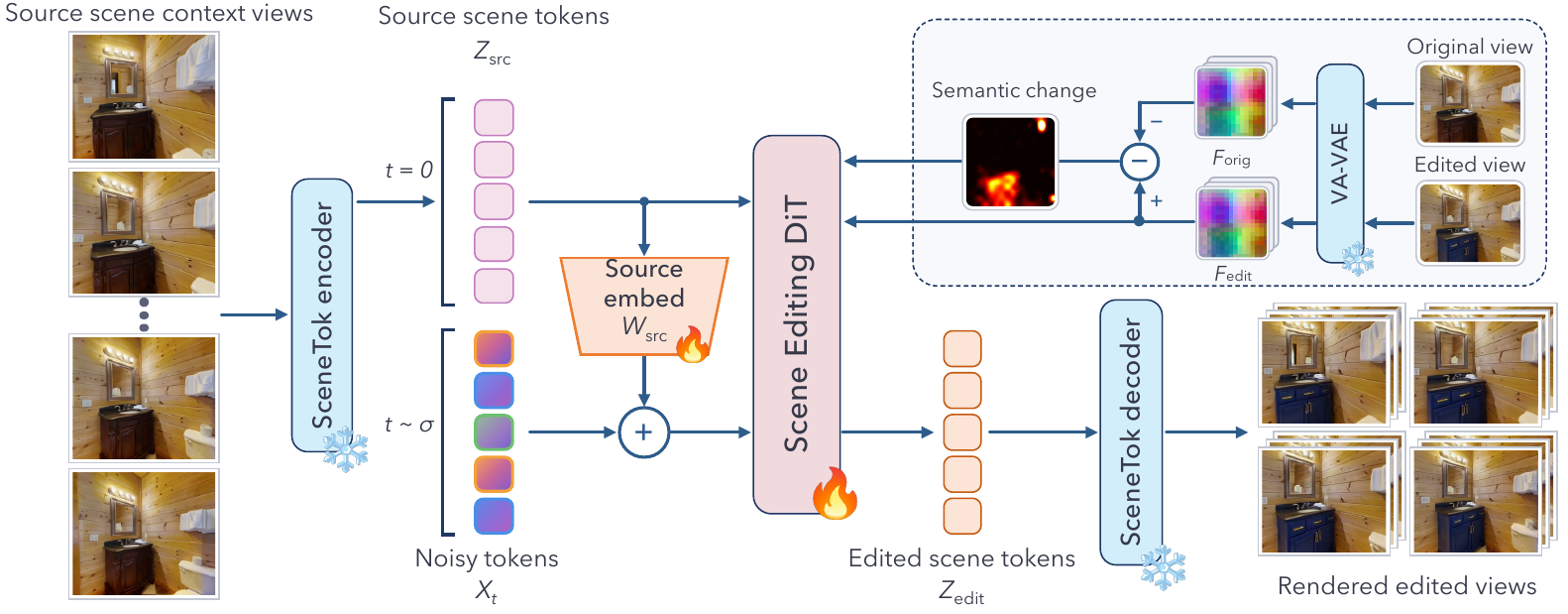}
    \caption{\textbf{Pipeline overview}. Given source scene tokens $\mathbf{Z}_{\mathrm{src}}$
    and a single updated view, our Scene Editing DiT
    generates edited scene tokens $\mathbf{Z}_{\mathrm{edit}}$.
    Source information is incorporated through additive
    injection into the noisy tokens $\mathbf{X}_t$ via a
    zero-initialized projection $W_{\mathrm{src}}$, followed
    by concatenation with clean source tokens. The edited view and its latent difference from
    the source view jointly guide the editing. Finally, the frozen decoder renders novel trajectories from the updated tokens.
    }
    \label{fig:pipeline}
    \vspace{-12pt}
\end{figure*}

\myparagraph{3D Scene Editing}
Early editing methods predominantly relied on per-instance optimization, distilling 2D generative priors into the 3D representation. One family of works~\cite{instructnerf2nerf, proteusnerf, instructgs2gs, gaussianeditor_chen, gaussianeditor_wang, proedit} employed dataset update techniques, alternating between editing rendered views and optimizing the underlying 3D representation. Others distilled 2D diffusion priors into 3D representations through score distillation sampling and its variants~\cite{dreameditor, voxe, ednerf, pds,delta}. To improve consistency, more recent methods incorporated geometry-aware and multi-view guidance into the editing process~\cite{wen2025intergsedit,dge,gaussctrl,editsplat}. DGE~\cite{dge} propagates edits through epipolar-constrained spatio-temporal attention, while EditSplat~\cite{editsplat} fuses multi-view information into the denoising process.
However, their reliance on 2D supervision can introduce cross-view inconsistencies that accumulate during 3D reconstruction, particularly for substantial geometric edits. Newer methods build on multi-view and video priors~\cite{tinker,vip3de,omni3dedit, editcast3d,jointedit3d}. Tinker~\cite{tinker} fine-tunes an image editor for multi-view editing and uses depth-conditioned video diffusion to generate the remaining views, limiting edits largely to appearance changes. Omni-3DEdit~\cite{omni3dedit} propagates the edit via a fine-tuned multi-view diffusion model~\cite{seva}. While promising, these methods perform view-level editing. Thus, edits often fail to propagate consistently to viewpoints farther from the edited view, and a separate reconstruction stage is needed for rendering novel viewpoints, exacerbating potential inconsistencies. In parallel, feed-forward approaches have emerged~\cite{vf-editor,edit3r,vggtedit}. Edit3r~\cite{edit3r}
jointly reconstructs and edits scenes in a feedforward pass, learning to resolve
inconsistencies through a pretext task. VGGT-Edit~\cite{vggtedit}
predicts text-conditioned residuals on point maps from a frozen
geometry backbone. Both operate in view space, either fusing
independently edited images or predicting per-pixel geometry corrections. At the object level, a set of methods edit within the latent space of native 3D generative models~\cite{trellis,voxhammer,3dlatte,nano3d}, but are limited to single assets and do not address the complexity of full scenes. Rather than test-time optimization or view-level edits, we update a compact scene-token representation, enabling consistent rendering across viewpoints and flexible manipulations.

%% file: sec/3_method.tex
\section{Method}
\label{sec:method}

We first introduce EdiTok, our method for updating scenes in token space (Sec.~\ref{subsec:editok}).
For training, we create source-edit pairs
through a scalable generation pipeline
(Sec.~\ref{sec:dataset}).
\subsection{EdiTok}
\label{subsec:editok}

\paragraph{Preliminary.} SceneTok~\cite{scenetok} is an autoencoder that encodes multiple views of a scene into latent tokens that can be rendered from novel views. Given $N$ input context views $\mathcal{I}_{\mathrm{ctx}}=\{I_i\}_{i=1}^{N}$ and their camera poses $\mathcal{P}_{\mathrm{ctx}}=\{p_i\}_{i=1}^{N}$, the encoder $\mathcal{E}_\phi$ predicts a latent token set $\mathbf{Z}\in\mathbb{R}^{K\times d}$ in a perceiver-style manner with learnable queries $\mathcal{Q}\in\mathbb{R}^{K\times d_H}$ ($d_H$ as the hidden dimensions of $\mathcal{E}$) that cross-attend and aggregate information from $\mathcal{I}_{\mathrm{ctx}}$ to produce $\mathbf{Z}$ with $d \ll d_H$:
\begin{equation}
    \mathbf{Z} = \mathcal{E}_\phi\!\left(\mathcal{Q}, \mathcal{I}_{\mathrm{ctx}}, \mathcal{P}_{\mathrm{ctx}}\right).
\end{equation}
The tokens are fed as keys and values to a generative decoder $\mathcal{D}_\psi$, which renders $M$ target video frames $\mathcal{I}_{tgt}=\{I_i\}_{i=1}^{M}$ by sampling from the conditional distribution given a camera trajectory $\mathcal{P}_{\mathrm{tgt}}=\{p_i\}_{i=1}^{M}$:

\begin{equation}
        \mathcal{I}_{\mathrm{tgt}}\sim p_\psi\!\left(\mathcal{I}_{\mathrm{tgt}}\mid\mathbf{Z}, \mathcal{P}_{\mathrm{tgt}}\right).
\end{equation}
SceneTok also proposes a generative model $\mathcal{F}_\theta$ that learns the conditional distribution of tokens $p_\theta(\mathbf{Z}\mid I_{\mathrm{cnd}}, \mathcal{A})$ given a single image $I_{\mathrm{cnd}}$ and a list of anchor poses $\mathcal{A}=\{p_i\}_{i=1}^{N}$, defining the spatial extent and layout. 

\myparagraph{Problem Formulation} We consider a source 3D scene $\mathcal{S}_{\mathrm{src}}$, represented by
$N$ posed views $\mathcal{I}_{\mathrm{src}}=\{I_i\}_{i=1}^{N}$ with camera poses $\mathcal{P}=\{p_i\}_{i=1}^{N}$, and an edited
view $I_{\mathrm{edit}}$ obtained from an image editor, either from a source view or a novel viewpoint. Our goal is to
transfer this edit to the underlying 3D scene while the unedited content is preserved.
We formulate this problem as updating a compact latent scene state in
token space conditioned on the edited view.
Following~\cite{scenetok}, we represent the source
scene using a set of learned tokens
$\mathbf{Z}_{\mathrm{src}}=
\mathcal{E}_{\phi}(\mathcal{I}_{\mathrm{src}},\mathcal{P})
\in\mathbb{R}^{K\times d}$, which jointly encode scene appearance and geometry without an
explicit 3D parameterization. We formulate a Scene Editing Diffusion
Transformer that operates on top of the source scene tokens  $\mathbf{Z}_{\mathrm{src}}$ and generates the edited scene tokens $\mathbf{Z}_{\mathrm{edit}}$
conditioned on the edited view $I_{\mathrm{edit}}$.

\myparagraph{Scene Editing Diffusion Transformer} We model the conditional distribution over the edited scene tokens given the source scene tokens and the edited view as:
\begin{equation}
    p_{\theta}\!\left(\mathbf{Z}_{\mathrm{edit}}\mid
        \mathbf{Z}_{\mathrm{src}},I_{\mathrm{edit}}\right).
    \label{eq:conditional_distribution}
\end{equation}
The transformer blocks alternate self-attention over scene tokens,
modulated by per-token timestep embeddings through adaptive layer
normalization (adaLN)~\cite{dit}, with cross-attention to a fixed conditioning context.
The context consists of the edited view $I_{\mathrm{edit}}$ encoded in the VA-VAE~\cite{vavae} latent
space and the latent difference between the original and edited view $\Delta_{\mathrm{sem}}$. We found that while the edited view guides the target appearance, it does not always explicitly identify the desired modifications (see \cref{sec:ablation}). Thus, to provide a more explicit edit signal, we
use the original view when available or render the source
scene at the edited view's camera pose $p_{\mathrm{edit}}$, yielding $I_{\mathrm{src}}^{(p_{\mathrm{edit}})}$, and compute the latent difference $\Delta_{\mathrm{sem}} =
\mathbf{F}_{\mathrm{edit}} -
\mathbf{F}_{\mathrm{orig}}$,
where $\mathbf{F}_{\mathrm{edit}} =
\ell(I_{\mathrm{edit}})$ and
$\mathbf{F}_{\mathrm{orig}} =
\ell(I_{\mathrm{src}}^{(p_{\mathrm{edit}})})$ and $\ell$ denotes the VA-VAE image encoder. Since the VA-VAE
latent space is aligned with DINOv2~\cite{dino2} features, this difference provides additional 
semantic guidance about the regions and attributes to be modified. Both $\Delta_{\mathrm{sem}}$ and $\mathbf{F}_{\mathrm{edit}}$ are converted into conditioning tokens through learned patch embeddings and receive the edited view pose information via token-wise addition of a patch embedding of its Pl\"{u}cker ray map.

\myparagraph{Source scene conditioning} To preserve the structural layout of the source scene and its unedited
content, we inject the source scene tokens through two complementary pathways:
source token concatenation and additive source injection, whose contributions we validate in \cref{sec:ablation}. Let $\mathbf{X}_t\in\mathbb{R}^{K\times d}$ be the noisy scene tokens at flow-matching timestep $t$.
We concatenate the source tokens along the sequence dimension. This extends the self-attention window, allowing the generated tokens to freely attend to and retrieve information from the reference scene tokens. Since source tokens function as conditioning and require fixed modulation across timesteps, they receive timestep
$t=0$ in the adaLN modulation, while the generated tokens follow the flow-matching trajectory. In addition, we inject source information directly into the noisy tokens through a zero-initialized linear projection $W_{\mathrm{src}}$.
This additive pathway further enhances the preservation of source content by providing a direct connection between corresponding source and generated token slots, i.e., tokens derived by the same learnable query in $\mathcal{Q}$. Formally,
\begin{equation}
\widetilde{\mathbf{X}}_t =
\mathbf{X}_t + W_{\mathrm{src}}(\mathbf{Z}_{\mathrm{src}}),
\quad
\mathbf{H}_t =
[\widetilde{\mathbf{X}}_t;\mathbf{Z}_{\mathrm{src}}]
\in\mathbb{R}^{2K\times d}.
\label{eq:source_conditioning}
\end{equation}
\myparagraph{Training} We train on paired source and edited scenes
$(\mathcal{S}^{\mathrm{src}}, \mathcal{S}^{\mathrm{edit}})$
with aligned camera trajectories
(Sec.~\ref{sec:dataset}).
For each pair, we sample a shared set of $N$
context views and encode them using the frozen SceneTok encoder, yielding 
the source and edited scene tokens
$\mathbf{Z}_{\mathrm{src}}$ and
$\mathbf{Z}_{\mathrm{edit}}$. We initialize the diffusion transformer weights from the scene-generation model of~\cite{scenetok}, trained at $512 \times512$ resolution on RealEstate10K~\cite{re10k}, DL3DV~\cite{dl3dv} and ScanNet++~\cite{scannetpp} and fine-tune the editing model with the flow matching objective in latent token space.
 Given the edited view $I_{\mathrm{edit}}$, the latent difference
$\Delta_{\mathrm{sem}}$, and the source and edited scene tokens
$\mathbf{Z}_{\mathrm{src}}$ and $\mathbf{Z}_{\mathrm{edit}}$, the scene editor is trained to predict a conditional velocity
field $v_{\theta}(\mathbf{X}_t,t\mid\mathbf{c})$ over the target edit tokens, where
$\mathbf{c}=(\mathbf{Z}_{\mathrm{src}},I_{\mathrm{edit}},
\Delta_{\mathrm{sem}})$ denotes the conditioning information.
Flow matching defines a probability path between the data distribution and the standard Gaussian noise distribution. For target
edited scene tokens $\mathbf{Z}_{\mathrm{edit}}$ and Gaussian noise
$\boldsymbol{\epsilon}\sim\mathcal{N}(\mathbf{0},\mathbf{I})$, a sample along this path at $t\in[0,1]$ is obtained by linear interpolation:
\begin{equation}
    \mathbf{X}_t = (1-t)\mathbf{Z}_{\mathrm{edit}}
                   +t\boldsymbol{\epsilon}.
    \label{eq:flow_path}
\end{equation}
The corresponding target velocity is
$\boldsymbol{\epsilon}-\mathbf{Z}_{\mathrm{edit}}$,
leading to the flow-matching objective:
\begin{equation}
\resizebox{0.9\linewidth}{!}{$\displaystyle
\mathcal{L}_{\mathrm{FM}}(\theta) =
\mathbb{E}_{t,\boldsymbol{\epsilon},\mathbf{Z}_{\mathrm{edit}},\mathbf{c}}
\big[\|
v_{\theta}(\mathbf{X}_t,t\mid\mathbf{c})
-(\boldsymbol{\epsilon}-\mathbf{Z}_{\mathrm{edit}})
\|_2^2\big].
$}
\label{eq:flow_matching}
\end{equation}

\begin{figure*}[t]
    \centering
    \includegraphics[width=0.95\linewidth]{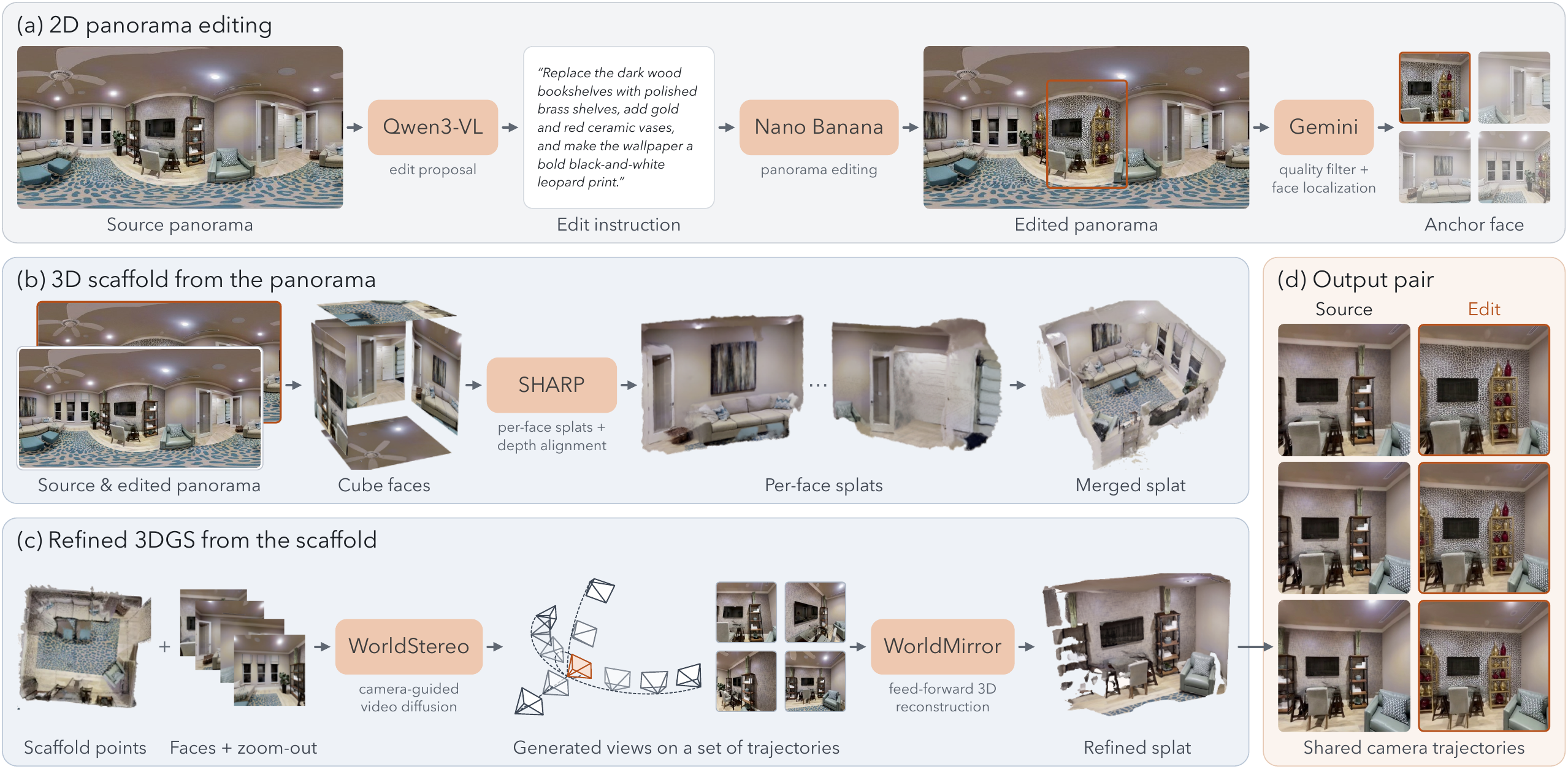}
    \caption{\textbf{Overview of our data generation pipeline.}
    \textbf{(a)}~Generating 2D panorama edits,
    \textbf{(b)}~Lifting source and edited panoramas to 3DGS scaffolds,
    \textbf{(c)}~Completing the scaffolds via video diffusion and feed-forward reconstruction,
    \textbf{(d)}~Rendering the source and edited 3D scenes along shared camera
    trajectories yields posed multi-view consistent source-edit pairs.}
    \vspace{-6pt}
    \label{fig:data_pipeline}
    \vspace{-9pt}
\end{figure*}

\myparagraph{Inference} During inference, we use classifier-free guidance to balance
source preservation and adherence to the edited view. We compose
velocity estimates under multiple conditions: the source scene tokens and
edited view jointly, the source scene tokens, and unconditional generation. Denoting these predictions
by $v_{\mathrm{src,img}}$, $v_{\mathrm{src}}$, and $v_{\varnothing}$,
respectively, the guided velocity is formulated as:
\begin{equation}
    \widehat{v}_{\theta} =
    v_{\varnothing}
    +s_{\mathrm{src}}(v_{\mathrm{src}}-v_{\varnothing})
    +s_{\mathrm{img}}(v_{\mathrm{src,img}}-v_{\mathrm{src}}),
    \label{eq:scene_cfg}
\end{equation}
where $s_{\mathrm{src}}$ controls the influence of the source scene tokens and
$s_{\mathrm{img}}$ controls edited-view guidance. Starting from Gaussian noise at $t=1$, we obtain the edited scene tokens
by integrating the guided flow ODE backward to $t=0$:
\begin{equation}
    \frac{d\mathbf{X}_t}{dt}
    = \widehat{v}_{\theta}(\mathbf{X}_t,t\mid\mathbf{c}),
    \qquad
    \mathbf{X}_1\sim\mathcal{N}(\mathbf{0},\mathbf{I}).
\end{equation}
The resulting tokens $\widehat{\mathbf{Z}}_{\mathrm{edit}}=\mathbf{X}_0$ can be rendered at arbitrary camera poses through the frozen SceneTok decoder.

\myparagraph{Extension to global editing} While our primary focus is on local scene updates, our framework can be extended for global transformations, such as changes in season or style. The distinction lies in the spatial extent of the edit and how far it should propagate beyond the edited view. Inspired by Emu Edit~\cite{emuedit}, to guide the generation
process toward the appropriate extent, we introduce a task indicator $\tau \in \{\text{local},\text{global}\}$, that is mapped to a learned embedding $E_{\tau}$ and added to the timestep embedding $\phi(t)$ to modulate each transformer block through adaLN:
\begin{equation}
  \mathbf{e}(t,\tau) = \phi(t) + \mathbf{E}_\tau[\tau],
  \qquad \tau \in \{\text{local}, \text{global}\}.
  \label{eq:task}
\end{equation}

\subsection{3D Editing Dataset Construction}
\label{sec:dataset}
 Training a model to perform general 3D scene updates requires paired source and edited 3D scenes, observed from shared viewpoints. To provide such supervision, we introduce a scalable data generation pipeline leading to AlterScenes-10k, a dataset of over 10K source-edit scene pairs derived from more than 3.5K real-world
panoramas. Our pipeline consists of three stages: (1) synthesizing source–edit panorama pairs; (2) lifting each panorama into a 3DGS scaffold that captures the visible scene geometry; and (3) refining and completing the scaffolds via camera-guided video diffusion and rendering source-edit view pairs along shared camera trajectories. The resulting data span diverse edit types, including object replacements, material, style, and component changes, additions and
removals, coordinated multi-object edits, and edit compositions, as well as global transformations such as seasonal and artistic style changes.

\myparagraph{Panorama Editing Pair Synthesis} We source panoramas from the Matterport3D polished~\cite{dit360} dataset, which includes indoor scenes and exterior environments from Matterport3D~\cite{matterport3d}. For each panorama, a vision-language model proposes candidate edit instructions, which are applied using a 2D image editor prompted to preserve the equirectangular format. A filtering step then discards implausible or inaccurate edits (\cref{fig:data_pipeline}(a)). We use Qwen3-VL~\cite{qwen3vl} and Gemini 3.1 Flash-Image~\cite{gemini31flashimage} for instruction generation and panorama editing, respectively. The next stages process both the source and edited panoramas independently.

\myparagraph{3DGS Scaffold Construction} In this stage, we construct a partial 3DGS scaffold capturing the geometry visible in each panorama, which serves as a reference for the subsequent view synthesis. We project the panorama into six perspective cube faces and reconstruct pixel-aligned Gaussians using SHARP~\cite{sharp}. To reduce depth disagreements at cube seams we fuse SHARP with DA360~\cite{da360} depth estimates in inverse depth space, similar to~\cite{geniesim} and merge the aligned splats into a unified 3DGS representation (\cref{fig:data_pipeline}(b)).

\myparagraph{Scene Completion and Reconstruction} This representation captures geometry visible in the panorama. Thus, we refine and complete disoccluded regions to enable novel-view rendering (\cref{fig:data_pipeline}(c),(d)). A vision-language model selects the face that best captures the edit as the reference viewpoint. We render an elevated, wider view of the scaffold and refine it using an image model trained for 3DGS-render repair. We then sample camera trajectories around this viewpoint and use WorldStereo~\cite{worldstereo}, a video diffusion model, to refine the 3DGS point cloud renders into photorealistic views, conditioned on the rendered trajectories and persistent references, including the cube faces and the refined wide-view image. Finally, WorldMirror~\cite{worldmirror} reconstructs a 
3DGS representation from the generated posed views. A filtering step discards scenes with blurry or distorted renders, as well as scenes that do not preserve the background of the source scene.

%% file: sec/4_experiments.tex
\begin{figure*}[t]
    \centering
    \includegraphics[width=\linewidth]{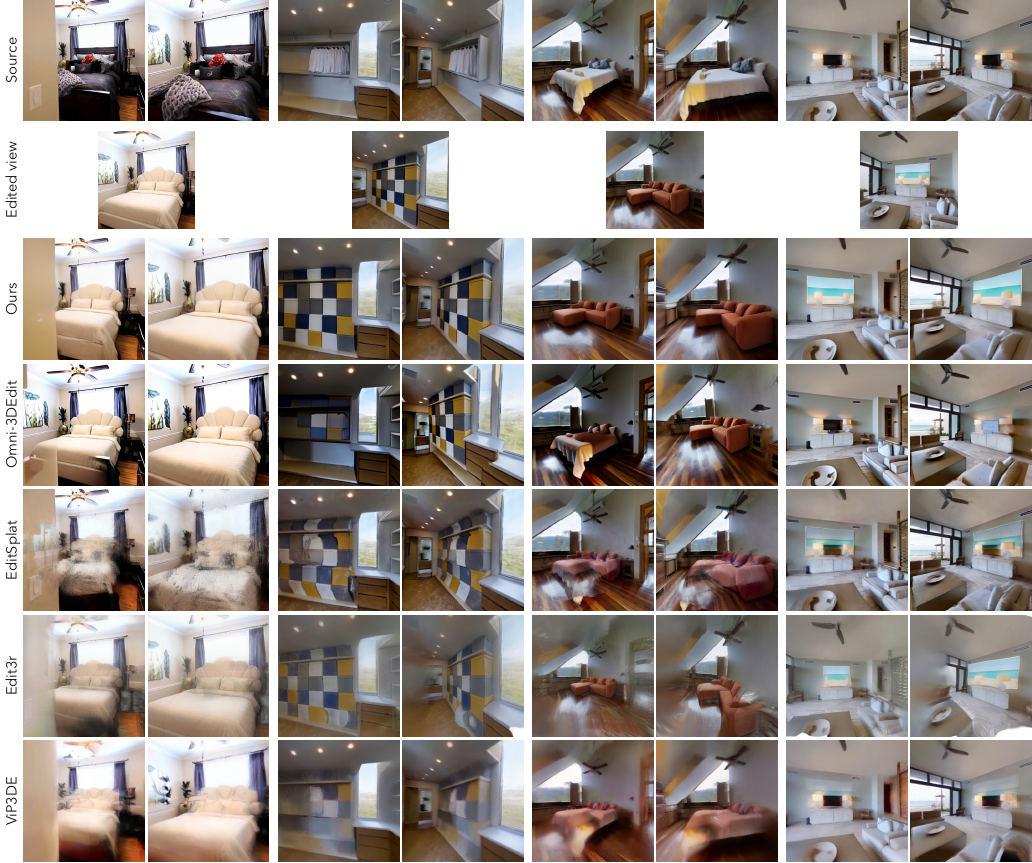}
    \caption{\textbf{Qualitative comparisons.} For EdiTok we show two rendered views from the updated tokens. While baseline methods show inconsistent or fading edits across views (Omni-3DEdit, ViP3DE) or artifacts and distorted geometry
    (EditSplat, Edit3r), our approach achieves precise and consistent edits wrt. the edited reference.}
    \vspace{-8pt}
    \label{fig:baselines}
\end{figure*}

\section{Experiments}
\label{sec:experiments}
\subsection{Experimental Setup}
\vspace{-0.1cm}

\myparagraph{Benchmarks} We evaluate our method on two benchmarks. The first is the
AlterScenes-10k test set, comprising 150 held-out edits
from unseen panoramas with paired ground-truth edited views. The second consists of 100 editing samples from the RealEstate10K~\cite{re10k} test set, measuring generalization
to real-world captured scenes. We edit reference views using Nano Banana 2~\cite{gemini31flashimage}, resulting in 1-4 distinct edits per scene. Both benchmarks cover diverse edit types, including a subset of global edits.
\input{tab/quantitative_alterscenes}

\myparagraph{Evaluation Metrics} We evaluate generation and editing quality using PSNR and LPIPS~\cite{lpips}, averaged over all rendered views of each scene. To measure both editing accuracy and background preservation, we report these metrics for both the edited regions and the background. To assess edit faithfulness, we use CLIP$_\text{dir,text}$~\cite{stylegan_nada} and CLIP$_\text{dir,view}$, which measure the alignment between visual changes and the text edit direction and the ground-truth image edit directions, respectively. Finally, we assess multi-view edit consistency using MEt3R~\cite{met3r}. We also conduct pairwise evaluations on both sets using
Gemini 3.1 Pro~\cite{gemini3}, comparing EdiTok against
each baseline based on instruction following and edit plausibility.

\myparagraph{Baselines} We consider four recent representative baselines, with publicly available implementations. We include EditSplat~\cite{editsplat}, an optimization-based method, Edit3r~\cite{edit3r}, a feed-forward model, the multi-view diffusion–based Omni-3DEdit~\cite{omni3dedit} and ViP3DE~\cite{vip3de}, which uses video diffusion with noise inversion to propagate an edit across viewpoints. For all baselines we use the same 2D editor as our method (Nano Banana 2~\cite{gemini31flashimage}).

\myparagraph{Implementation Details}
The Scene Editing DiT is fine-tuned with LoRA adapters~\cite{lora} of rank 64. The newly introduced layers, namely the source projection $W_\text{src}$ and the patch embedding of $\Delta_\text{sem}$, are zero-initialized and trained from scratch. We train for 40k iterations on two NVIDIA H200 GPUs with an effective batch size of 32, using AdamW~\cite{adamw} with a learning rate of $1 \times 10^{-4}$ and a linear warm-up over the first 1k iterations. To allow classifier-free guidance, we independently drop the edited view and the source scene tokens, each with a probability of $10\%$. At inference, we sample the edited scene tokens with 15 Euler steps and a timestep shift of 4, using $s_\text{img}=1.5$ and $s_\text{src}=2.0$. Generating the edited scene tokens takes 5 seconds on an NVIDIA H100 GPU, and rendering a 128-frame trajectory takes fewer than 11 seconds.

\input{tab/quantitative_realestate}
\input{tab/tab_gemini}

\subsection{Results}
\begin{figure}[!t]
  \centering
  \includegraphics[width=\linewidth]{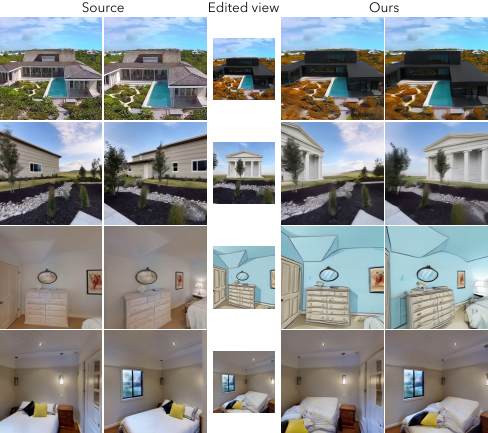}
  \caption{\textbf{Generalization in editing.} We support global edits (third row) and generalize to unseen scenarios such as aerial views (top) and non-rigid edits (bottom). }
  \label{fig:qual}
    \vspace{-12pt}

\end{figure}

\myparagraph{Qualitative Results}
As shown in ~\cref{fig:baselines} and~\cref{fig:qual}, our method produces multi-view consistent, precise edits. It can handle
challenging geometric edits, such as turning a bed into a sofa, or adding a wall of boxes, while preserving unedited regions and can generalize to unseen edit scenarios, such as aerial views of buildings and non-rigid state changes (~\cref{fig:qual}). As shown in ~\cref{fig:baselines}, Omni-3DEdit~\cite{omni3dedit} often blends edits with the source scene at distant camera viewpoints (e.g., the bed merged with the sofa). EditSplat~\cite{editsplat} exhibits blending artifacts, due to its multi-view fusion mechanism (e.g., the original bed under the sofa). Edit3r~\cite{edit3r} transfers the edit to nearby views but produces blurred and warped geometry at distant viewpoints, while ViP3DE~\cite{vip3de} propagates texture but struggles with shape.

\myparagraph{Quantitative Results} Results in Tables~\ref{tab:baselines} and~\ref{tab:re10k} support the visual findings. EdiTok outperforms baselines on both the AlterScenes-10k and RealEstate10K datasets, achieving better edit quality with competitive background preservation (PSNR, LPIPS), multi-view consistency (MEt3R), and semantic alignment with the text prompt and edited image (CLIP scores). 
Omni-3DEdit's inconsistent edit propagation is reflected in its high MEt3R score in Table~\ref{tab:baselines}. ViP3DE often underapplies edits (~\cref{fig:baselines}), consistent with its low PSNR and CLIP scores.
Edit3r produces blurred renders in edited and unedited regions as reconstructions merged from multiple inputs disagree across views. EditSplat's dependency on depth maps and input edit inconsistencies affect the edit-region metrics and CLIP scores. Its preservation scores are high due to masks by LangSAM~\cite{sam}, while we use no masks. Finally, pairwise comparisons using Gemini 3.1
Pro~\cite{gemini3} show a clear preference for
EdiTok (\cref{tab:gemini}).

\begin{figure*}[!t]
  \centering
  \includegraphics[width=0.76\textwidth]{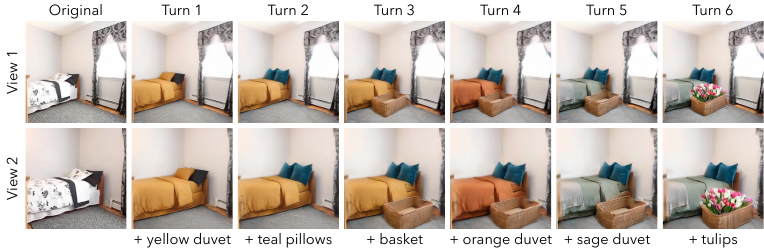}\hfill
  \includegraphics[width=0.23\textwidth]{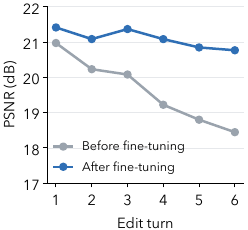}
      \vspace{-5pt}
  \caption{\textbf{Multi-turn editing.} \emph{Left:} six consecutive edits to a RealEstate10K scene, applied to the scene tokens of the previous turn after fine-tuning. \emph{Right:} Rollout fine-tuning preserves visual fidelity (PSNR) across multiple editing turns
on 40 held-out test chains.}
    \label{fig:seq_edit}
    \vspace{-12pt}
\end{figure*}
\subsection{Applications}

\paragraph{Multi-turn Progressive Editing.}
\begin{figure}[!t]
  \centering
  \includegraphics[width=\linewidth]{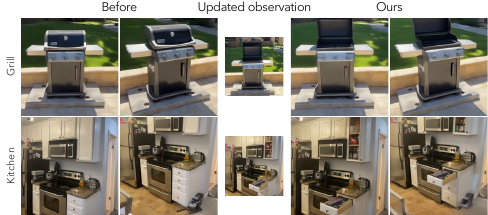}
  \caption{\textbf{Real-world scene state updates.} Our method can be used for updating scene states based on new evidence, indicating potential application in spatial world modeling. }
  \vspace{-13pt}
  \label{fig:change}
\end{figure}
\begin{figure}[ht]
  \centering
  \includegraphics[width=\linewidth]{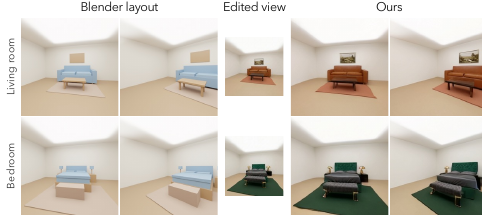}
  \caption{\textbf{Transforming Blender layouts into textured scenes.} }
        \vspace{-14pt}
  \label{fig:blender}
\end{figure}
We consider progressive, multi-turn editing, where an initial scene representation $\mathbf{Z}^{(0)} = \mathcal{E}_\phi(\mathcal{I}_{\mathrm{src}}, \mathcal{P})$ is sequentially updated from edited views $I_{\mathrm{edit}}^{(1)}, \dots, I_{\mathrm{edit}}^{(L)}$, yielding a sequence of states $\mathbf{Z}^{(1)}, \dots, \mathbf{Z}^{(L)}$. While conventional approaches require decoding the edited scene to pixels and re-encoding it through a VAE at each turn, our method accumulates updates directly in token
space, avoiding the propagation of VAE compression artifacts. We evaluate under sequential rollout where each turn takes the method’s own previous generated tokens: $\widehat{\mathbf{Z}}^{(j)} \sim p_\theta\big(\cdot \mid \widehat{\mathbf{Z}}^{(j-1)}, I_{\mathrm{edit}}^{(j)}\big)$.
 However, models trained with teacher forcing often suffer from error accumulation during autoregressive inference, as distribution shifts compound across steps. To allow the model to adapt to its own previous predictions and learn to rectify drifts, we apply self-rollout fine-tuning, where we fine-tune the model directly on its own generated chains. We use our data generation pipeline to construct multi-turn editing trajectories for training and testing. To augment training, we add simulated chains from stacked single-step edits where the edit is reverted between steps.  As shown in ~\cref{fig:seq_edit}, our method can preserve accuracy and fidelity over longer chains.

\myparagraph{Real-world Scene Evolution}
Our method learns to evolve scene states given updated observations, extending beyond edits by 2D image editors to real-world changes.
To show this potential, we use samples from the World Across Time (WAT) dataset~\cite{cai2023clnerf}, which contains scene scans captured at different times with appearance and geometry changes. We encode the initial capture into source scene tokens and condition on a single view from the updated scene. As shown in ~\cref{fig:change}, our method generalizes to real-world changes and edit types, not seen in training, such as articulation changes.

\myparagraph{Painting 3D Layouts}
Our token editing formulation naturally extends to transforming 3D layouts into photorealistic scenes. We construct a coarse layout from geometric primitives in Blender~\cite{blender} and encode the rendered trajectories into tokens. An off-the-shelf 2D editor transforms a rendered view into a photorealistic image. The layout tokens serve as source tokens, guiding the 3D structure, while the edited view controls details and appearance. To further preserve the layout, we adopt SDEdit-style~\cite{sdedit} initialization, adding intermediate noise to the scene tokens instead of starting from pure noise. ~\cref{fig:blender} shows two examples.

\subsection{Ablations}
\label{sec:ablation}
We ablate key design choices on the AlterScenes-10k test set.
Removing the latent difference $\Delta_{\mathrm{sem}}$
reduces full-frame and edit-region PSNR by 0.59 and
0.88 dB, respectively, showing the benefit of an edit-localization signal. Removing source-token concatenation causes a large drop in full-frame PSNR (1.70 dB), as the model reproduces the unedited regions less faithfully. Removing the additive pathway $W_{\mathrm{src}}$ reduces full-frame PSNR by 0.43 dB, suggesting that this module complements concatenation.

%% file: tab/quantitative_alterscenes.tex
\begin{table*}[t]
  \centering
  \small
  \setlength{\tabcolsep}{4pt}
  \renewcommand{\arraystretch}{0.95}
  \begin{tabular}{l cc cc cc c}
    \toprule
    & \multicolumn{2}{c}{Edit region}
    & \multicolumn{2}{c}{Background}
    & \multicolumn{2}{c}{CLIP score}
    & Consistency \\
    \cmidrule(lr){2-3} \cmidrule(lr){4-5}
    \cmidrule(lr){6-7} \cmidrule(lr){8-8}
    Method
    & PSNR$_\text{in}\uparrow$ & LPIPS$_\text{in}\downarrow$
    & PSNR$_\text{out}\uparrow$ & LPIPS$_\text{out}\downarrow$
    & CLIP$_\text{dir,text}\uparrow$ & CLIP$_\text{dir,view}\uparrow$
    & MEt3R$\downarrow$ \\
    \midrule
    EditSplat~\cite{editsplat}   & 17.65 & 0.481 & 23.53 & \textbf{0.220} & 0.050 & 0.40 & 0.146 \\
    Edit3r~\cite{edit3r} & 15.61 & 0.529 & 17.92 & 0.362 & 0.056 & 0.39 & 0.188 \\
    Omni-3DEdit~\cite{omni3dedit} & 17.53 & 0.335 & 21.38 & 0.264 & 0.077 & 0.52 & 0.190 \\
    ViP3DE~\cite{vip3de} & 16.77 & 0.382 & 23.96 & 0.312 & 0.052 & 0.42 & 0.141 \\
    \midrule
    \rowcolor{rowhighlight} Ours & \textbf{20.63} & \textbf{0.284}
         & \textbf{24.04} & 0.237
         & \textbf{0.092} & \textbf{0.59}
         & \textbf{0.119} \\
    \bottomrule
  \end{tabular}
  \caption{\textbf{Quantitative comparison on AlterScenes-10k.}
  PSNR and LPIPS evaluate the edit region and background.
  CLIP scores measure text and view directional similarity,
  while MEt3R measures multi-view consistency.}
  \label{tab:baselines}
  \vspace{-8pt}
\end{table*}

%% file: tab/quantitative_realestate.tex
\begin{table}[t]
  \centering
  \small
  \setlength{\tabcolsep}{6pt}
  \renewcommand{\arraystretch}{0.9}
  \setlength{\aboverulesep}{0.2ex}
  \setlength{\belowrulesep}{0.3ex}
  \begin{tabular}{lccc}
    \toprule
    Method & CLIP$_\text{dir,text}\uparrow$ & CLIP$_\text{dir,view}\uparrow$ & MEt3R$\downarrow$ \\
    \midrule
    EditSplat~\cite{editsplat}   & 0.06 & 0.33 & 0.076 \\
    Edit3r~\cite{edit3r}     & 0.09 & 0.42 & 0.077 \\
    Omni-3DEdit~\cite{omni3dedit} & 0.11 & 0.55 & 0.079 \\
    ViP3DE~\cite{vip3de} & 0.08 & 0.39 & 0.063 \\
    \midrule
    \rowcolor{rowhighlight} Ours        & \textbf{0.13} & \textbf{0.60} & \textbf{0.055} \\
    \bottomrule
  \end{tabular}
  \vspace{-4pt}
  \caption{\textbf{Comparison on RealEstate10K edits.} We report reference-free metrics due to the lack of ground truth.}
  \label{tab:re10k}
  \vspace{-6pt}
\end{table}

%% file: tab/tab_gemini.tex
\begin{table}[t]
    \centering
    \setlength{\tabcolsep}{5pt}
    \resizebox{\linewidth}{!}{%
    \begin{tabular}{l cccc}
    \toprule
    & Omni-3DEdit~\cite{omni3dedit} & EditSplat~\cite{editsplat} & ViP3DE~\cite{vip3de} & Edit3r~\cite{edit3r} \\
    \midrule
    EdiTok win rate & 82.4\% & 84.0\% & 77.2\% & 81.2\% \\
    \bottomrule
    \end{tabular}}
    \caption{\textbf{Pairwise evaluation with Gemini 3.1 Pro~\cite{gemini3}.}
    Percentage of comparisons in which EdiTok wins
    over each baseline.}
    \vspace{-9pt}
    \label{tab:gemini}
\end{table}

%% file: sec/5_conclusion.tex
\section{Conclusion}

In this work, we introduce EdiTok, a novel and efficient approach to 3D scene editing that learns scene updates in a compact token space from a single edited view. Leveraging our pipeline for generating 3D source-edit pairs from real-world panoramas, our model learns generalizable editing capabilities. Beyond outperforming existing approaches, EdiTok shows the promise of directly updating a latent scene state for progressive editing and modeling real-world changes, moving towards 3D representations that evolve with new observations.
\label{sec:conclusion}